\documentclass[letterpaper, 10 pt, conference]{ieeeconf}
\IEEEoverridecommandlockouts
\usepackage{booktabs}
\usepackage{multirow}
\usepackage{float}
\usepackage{cite}
\usepackage{amsmath,amssymb,amsfonts}
\usepackage{algorithmic}
\usepackage{graphicx}
\usepackage{textcomp}

\usepackage[table]{xcolor}
\usepackage{capt-of}
\def\BibTeX{{\rm B\kern-.05em{\sc i\kern-.025em b}\kern-.08em
    T\kern-.1667em\lower.7ex\hbox{E}\kern-.125emX}}

\DeclareRobustCommand{\rev}[1]{#1}

\newif\ifThorShowExamples
\ThorShowExamplestrue

\begin{document}






\title{\LARGE \bf
Thor2: Force-Aware Humanoid Whole-Body Control from\\
Aligned Motion--Force Priors
}


\author{
Gangyang Li$^{1}$,
Weitao Zhang$^{1}$,
Hongwu Wang$^{1}$,
Hongzhe Shi$^{1}$,
Chenhao Yu$^{1}$,
Zhongyuan Wang$^{1}$,
Shaqi Luo$^{1,\dagger}$\\
$^{1}$Beijing Academy of Artificial Intelligence
\thanks{$^{\dagger}$Corresponding author.}
}

\maketitle
\thispagestyle{empty}
\pagestyle{empty}


\begin{abstract}
Humanoid robots performing contact-rich tasks must maintain motion tracking accuracy and whole-body balance under external loads. However, conventional imitation learning relies on kinematic-only demonstrations lacking synchronized forces, whereas heuristic synthetic forces in simulation fail to capture realistic motion--force phase coupling and often degrade unloaded tracking fidelity. We present Thor2, a force-aware whole-body control framework learned from synchronized motion--force demonstrations. Our portable acquisition system integrates VR motion capture with bimanual 3-axis force sensing to record spatiotemporally aligned whole-body poses and hand forces, which undergo dynamics-feasible scaling and are mixed with large-scale open-source motions under random hand perturbations. Through a four-stage progressive training paradigm, Thor2 introduces a bounded feature-space residual branch to mitigate representational interference during load adaptation, paired with a state estimator that implicitly infers force-aware latents from observation history without hand force sensors at deployment. On the Unitree G1, Thor2 preserves unloaded tracking fidelity while raising simulated loaded tracking success to 85.3\% (7.2 percentage points above the strongest baseline), and transfers zero-shot from simulation to the real robot for diverse forceful tasks. Beneath high-level vision--language--action (VLA) policies, Thor2 further boosts closed-loop autonomous manipulation success in simulated dynamic cart pushing and pulling by up to 50 percentage points.
\end{abstract}


\section{Introduction}

In recent years, portable whole-body teleoperation has lowered the barrier to collecting human motion demonstrations, enabling general motion-tracking policies trained on large-scale motion data to reproduce diverse whole-body behaviors in real-world environments~\cite{sonic,twist2,gentlehumanoid,gmt,h2o,omnih2o}. In free-space or light-contact scenarios, replicating reference poses and trajectories typically suffices. However, as applications expand to real-world contact-rich tasks\rev{---such as pushing, pulling, lifting, opening heavy doors, and towing carts---external hand forces vary sharply across contact phases and propagate through the upper limbs to affect torso posture and lower-limb support.} Consequently, the robot must coordinate its arms, torso, and lower limbs to compensate for external forces while executing the reference motion.

To improve policy robustness under load, existing studies adopt a \rev{synthetic force-modeling paradigm} that injects heuristic loads or virtual contact reactions in simulation\rev{---such as random 3D perturbations, predefined wrist payloads, or virtual spring--damper forces}~\cite{falcon,heft,brace}. \rev{Despite improving load robustness, heuristic, motion-decoupled force modeling suffers from two fundamental limitations. First, kinematic trajectories alone are dynamically ambiguous:} a similar forward-leaning reaching motion may correspond to pushing an object, pulling a handle, bracing for support, or not yet making contact, each demanding distinct contact timing, force direction, and whole-body balance coordination. 
\rev{Second, training under motion-decoupled synthetic loads introduces a severe robustness--fidelity trade-off: forcing a policy to brace against unaligned perturbations degrades unloaded tracking accuracy, while simplified load assumptions till incur substantial global root drift and large tail hand deviations} under sustained multi-directional contact.
\rev{Overcoming these limitations requires real interaction forces aligned with human motion. However,} widely used motion datasets record only kinematic poses and keypoints, rarely providing synchronized bimanual interaction forces.

\begin{figure}[!t]
    \centering
    \includegraphics[width=1.0\linewidth]{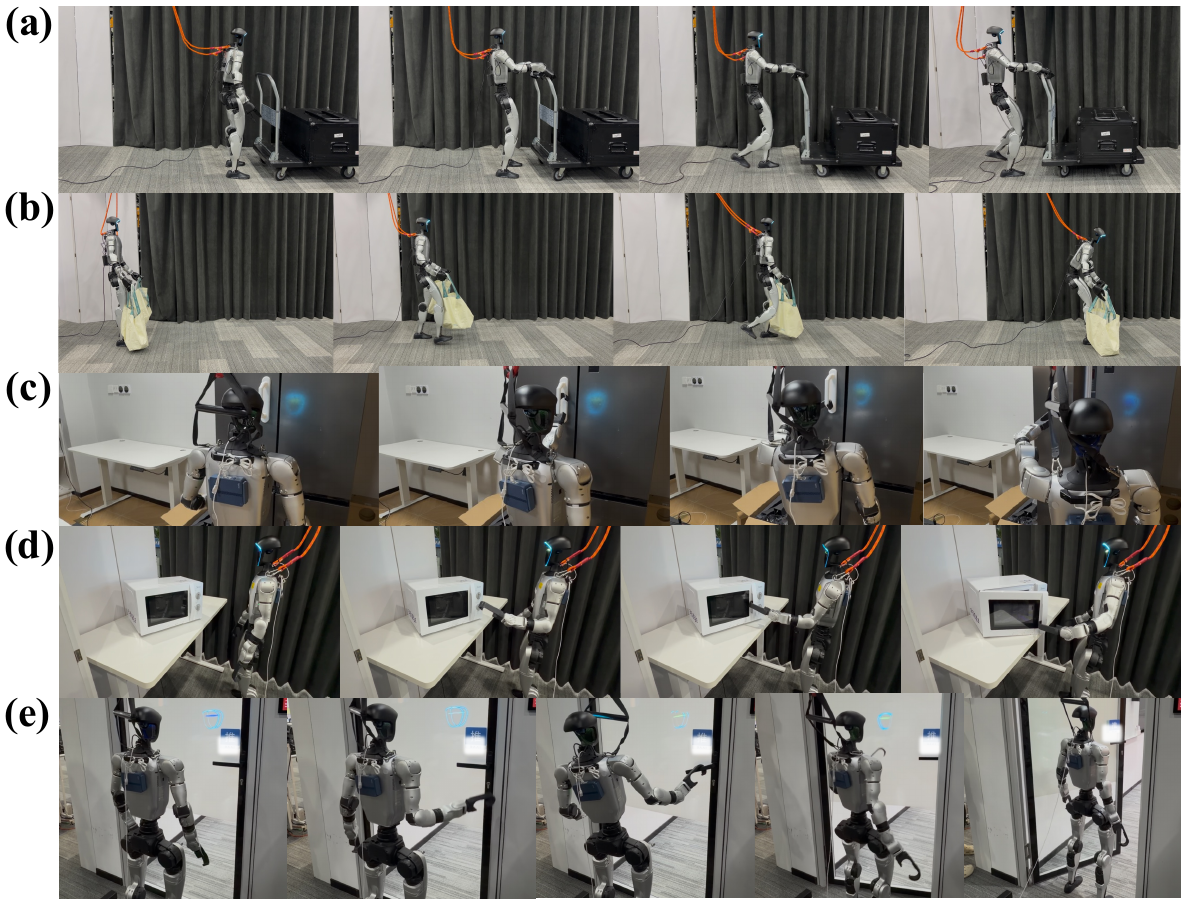}
    \caption{Real-world contact-rich whole-body manipulation with Thor2 on the Unitree G1 via real-time VR teleoperation:
        (a) pulling a loaded cart,
        (b) lifting a water bag,
        (c) opening a refrigerator door,
        (d) opening a microwave door, and
        (e) opening a heavy conference-room door.
        Snapshots in each row progress from left to right.}
    \label{fig:real_world_tasks}
\end{figure}

\begin{figure*}[!t]
    \centering
    \includegraphics[width=0.9\linewidth]{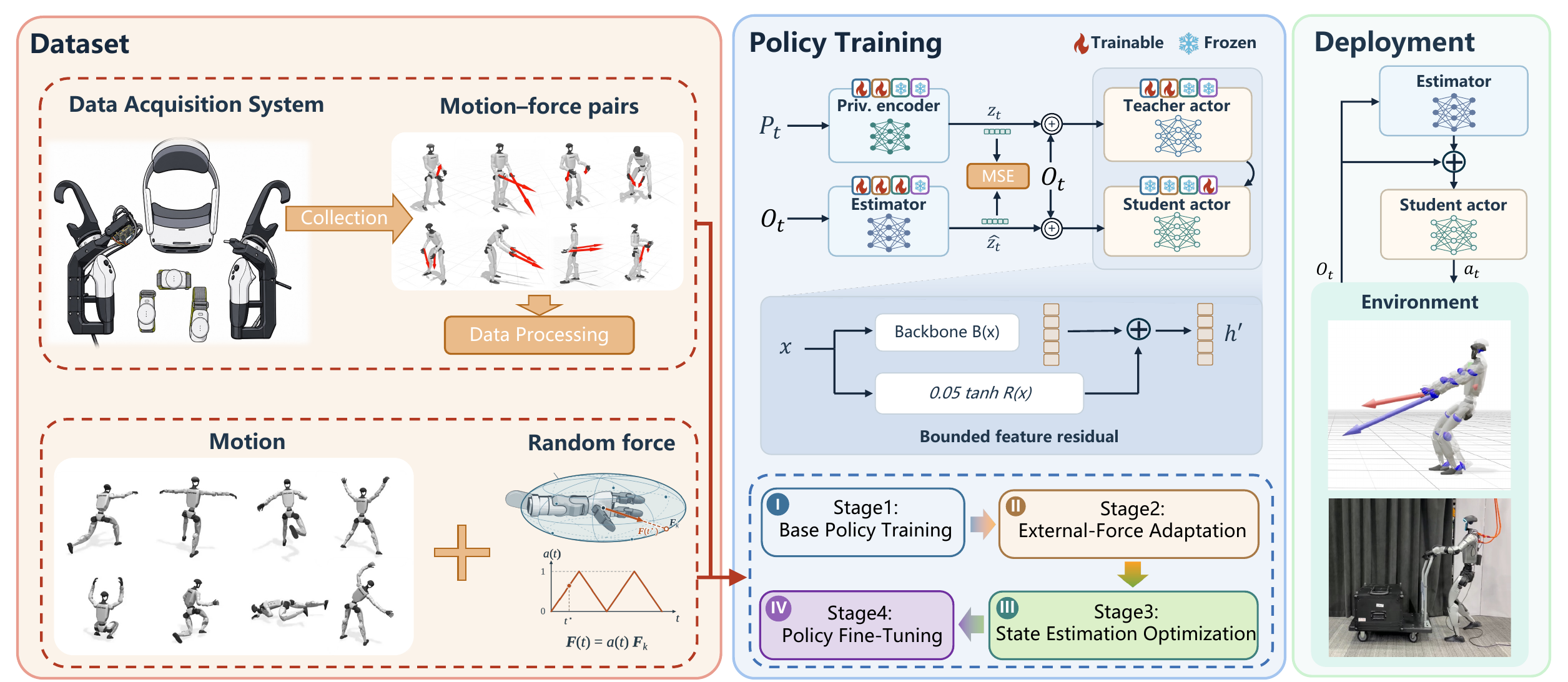}
    \caption{Overview of the proposed framework.
    \textbf{(a) Dataset.} Wearable motion capture and bimanual 3-axis force sensors record synchronized demonstrations, which are processed and mixed with random-force open-source motions.
    \textbf{(b) Policy training.}
    The policy first learns to track reference motion trajectories without external hand loads. We then introduce hand loads and use a feature-space residual network to improve the policy's ability to adapt to external forces. Finally, we optimize the state estimator and fine-tune the control policy.
    \textbf{(c) Deployment.} The frozen estimator and student policy execute in simulation and on hardware without force sensors or privileged inputs.}

    \label{fig:four_stage_framework}
\end{figure*}

To address these limitations, we propose \rev{Thor2}, a force-aware whole-body control framework that \rev{shifts from heuristic, motion-decoupled force modeling to phase-aligned human motion--force priors}. We first build a portable acquisition system that synchronously captures whole-body human motion and bimanual interaction forces during contact-rich tasks. \rev{We then process the collected demonstrations via dynamics-feasible force retargeting and phase-aligned augmentation, and combine them with large-scale open-source motions under random hand perturbations to balance task-specific interaction priors with scalable motion coverage.} Finally, we introduce bounded feature-space residual adaptation within a teacher--student framework to improve load adaptation while preserving \rev{unloaded tracking fidelity}. \rev{On the Unitree G1, Thor2 not only substantially reduces root drift and hand tracking error in multi-load simulation tracking, but also transfers zero-shot to the real robot for forceful tasks(Fig.~\ref{fig:real_world_tasks}), providing a reliable low-level execution foundation for autonomous cart pushing and pulling with high-level VLA policies.}

The main contributions of this work are as follows:
\begin{itemize}
    \item We develop a portable synchronized whole-body motion and bimanual 3D force capture system, paired with a dynamics-feasible force scaling and phase-aligned augmentation pipeline to convert contact-rich human demonstrations into humanoid motion--force priors under actuation and support limits.

    \item We propose \rev{Thor2}, a force-aware whole-body control framework \rev{learned from aligned motion--force priors, pairing} bounded feature-space residual adaptation \rev{with history-based implicit state estimation to balance load adaptation and unloaded tracking fidelity without hand force sensors at deployment.}

    \item \rev{We confirm the effectiveness of phase-aligned motion--force priors across simulation and real-world experiments, demonstrating that Thor2 outperforms existing baselines under external loads while preserving high unloaded tracking fidelity, and achieves both zero-shot real-world contact-rich transfer and consistent gains in high-level VLA autonomous manipulation.}
\end{itemize}

\section{Related Work}
\subsection{\rev{Humanoid Whole-Body Tracking and Force-Aware Control}}

Learning humanoid whole-body motion tracking from human demonstrations has progressed rapidly from physics-based character animation~\cite{peng2018deepmimic, peng2021amp} to scalable teleoperation and generalizable control. Early teacher--student pipelines including H2O~\cite{h2o}, OmniH2O~\cite{omnih2o}, and HumanPlus~\cite{humanplus} enabled end-to-end whole-body imitation, while recent frameworks advance agility and motion coverage via residual dynamics alignment (ASAP~\cite{asap}), guided diffusion (BeyondMimic~\cite{beyondmimic}), adaptive sampling and unified representations (ExBody2~\cite{ji2026exbody2}, GMT~\cite{gmt}, SONIC~\cite{sonic}), and Behavioral Foundation Models (BFMs~\cite{tirinzoni2025zero}). \rev{Although these frameworks substantially improve motion coverage and tracking fidelity, they generally do not explicitly model the phase-dependent hand interaction forces associated with human reference motions, limiting their reliability under sustained contact-rich loads.}

To handle external loads, recent controllers incorporate synthetic force models during training: FALCON~\cite{falcon} applies random 3D forces to both hand end-effectors under joint torque constraints\rev{, improving disturbance rejection but lacking phase alignment with reference motions}; HEFT~\cite{heft} sets per-clip load upper bounds with a windowed curriculum of nearly vertical downward wrist payloads\rev{, targeting vertical carrying rather than multi-directional manipulation}; \rev{and BRACE~\cite{brace} pairs random triangular force pulses with virtual spring--damper reactions, relying on handcrafted contact dynamics rather than measured human interaction. While effective within their assumed regimes, these motion-decoupled heuristics miss real force--posture phase coupling and can degrade unloaded tracking fidelity. Meanwhile, prior work Thor~\cite{thor} coordinates decoupled body-part policies via an analytical quasi-static torso-tilt objective under synthetic forces, precluding general whole-body trajectory tracking. Evolving from Thor toward unified whole-body control, Thor2 shifts from analytical heuristics and purely synthetic loads to phase-aligned human motion--force priors alongside random hand disturbances, using bounded feature-space residual adaptation to preserve unloaded tracking fidelity and distilling force awareness into a sensorless state estimator.}

\subsection{Human Demonstration Data for Physical Interaction}

Mainstream human demonstration archives such as AMASS~\cite{mahmood2019amass} and whole-body human--object interaction datasets like BEHAVE~\cite{bhatnagar2022behave} and OMOMO~\cite{li2023object} record only kinematic body poses or object trajectories, leaving contact-rich interactions dynamically ambiguous. Recent efforts incorporating force measurements remain ill-suited for humanoid whole-body loco-manipulation: force-aware demonstration systems (e.g., ForceMimic~\cite{liu2025forcemimic} and FACTR~\cite{liu2025factr}) are confined to fixed-base tabletop manipulation without whole-body balance coupling, whereas biomechanics datasets (e.g., AddBiomechanics~\cite{werling2023addbiomechanics} and GroundLink~\cite{han2023groundlink}) rely on force plates for ground reaction forces while lacking upper-body interaction loads. \rev{Thor2 bridges this gap through a portable acquisition and dynamics-feasible retargeting pipeline that combines whole-body kinematics, bimanual 3D interaction forces, temporal phase correspondence, and humanoid-feasible force processing.}

\section{Method}

\rev{Fig.~\ref{fig:four_stage_framework} illustrates the overall framework of Thor2. We synchronously capture human whole-body motions and bimanual 3D interaction forces during contact-rich tasks, and process them via dynamics-feasible retargeting and phase-aligned augmentation to build a dual-source training corpus. We then train a force-aware whole-body controller through a four-stage pipeline with bounded feature-space residual adaptation, enabling sensorless load-bearing tracking at deployment.}

\subsection{\rev{Portable Synchronized Motion--Force Acquisition}}

\begin{figure}[!t]
    \centering
    \includegraphics[width=1.0\linewidth]{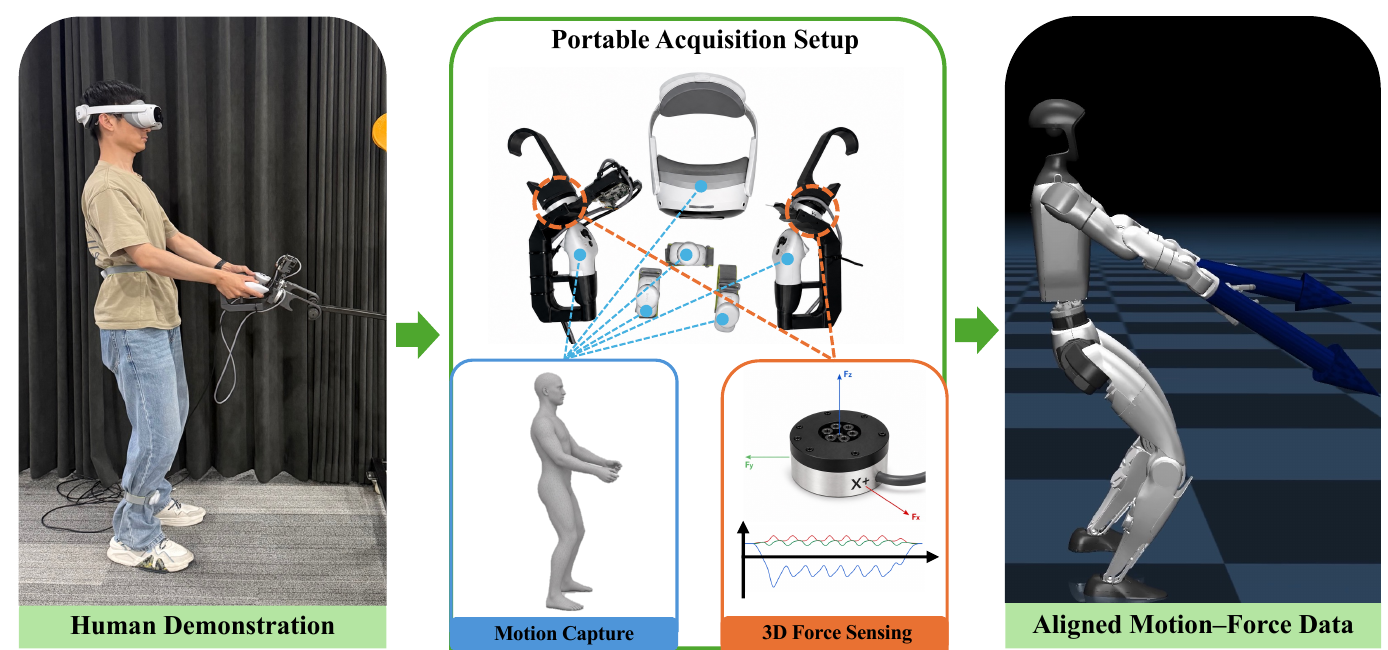}
    \caption{\rev{Portable acquisition setup for synchronized capture of whole-body human motion and bimanual 3D hand interaction forces.}}
    \label{fig:acquisition_system}
\end{figure}

\rev{To synchronously capture human motion and hand interaction loads during real-world contact-rich tasks, we develop a camera-free portable data acquisition system (Fig.~\ref{fig:acquisition_system}). 
For motion capture, a wearable PICO 4 Ultra setup---comprising a head-mounted display, two handheld controllers, one waist and two ankle motion trackers (up to 200\,Hz tracking rate with ${\sim}20$\,ms latency)---tracks the operator's head, hands, pelvis, and feet to reconstruct whole-body poses via built-in full-body inverse kinematics (IK).
For force sensing, a compact multi-axis force sensor (HKVL-56B, $\pm 200\,\mathrm{N}$ range, 1000~Hz sampling rate) is mounted at each hand to measure 3D hand--environment interaction forces $\mathbf{F}_S \in \mathbb{R}^{3}$.}

\rev{During recording, the motion and force streams are timestamp-aligned under a unified clock, and raw force signals undergo zero-offset calibration, gravity compensation, and low-pass filtering. To establish spatial correspondence between pose and force measurements, the measured 3D external reaction force $\mathbf{F}_S$ in the sensor frame $S$ is mapped to the local hand frame $H$ via a calibrated rigid-body rotation $R_{H\leftarrow S} \in \mathrm{SO}(3)$:}
\begin{equation}
\mathbf{F}_H = R_{H\leftarrow S}\,\mathbf{F}_S .
\label{eq:force_frame_transform}
\end{equation}
At each synchronized timestep, the system records the whole-body pose and the transformed bimanual 3D forces $\mathbf{F}_H \in \mathbb{R}^3$ as a frame-aligned demonstration tuple.

\begin{table*}[t]
    \centering
    \caption{Whole-body tracking performance of five Thor2 training configurations on the self-collected demonstration test set under three hand-loading conditions. Best results are in \textbf{bold}, and second-best are \underline{underlined}.}

    \label{tab:thor2_sim_results}
    \footnotesize
    \setlength{\tabcolsep}{5.9pt}
    \resizebox{0.95\textwidth}{!}{%
    \begin{tabular}{lccccccc}
        \hline
         \noalign{\vskip 1.5pt}
        Variant
        & FATS (0--100)$\uparrow$
        & TSR (\%)$\uparrow$
        & $E_{\mathrm{U}}$ (mm)$\downarrow$
        & $E_{\mathrm{L}}$ (mm)$\downarrow$
        & $E_{\mathrm{R}}$ (m)$\downarrow$
        & $E_{\mathrm{rot}}$ ($^{\circ}$)$\downarrow$
        & $E_{\mathrm{H}}^{95}$ (mm)$\downarrow$ \\[1.5pt]
        \hline
        \rowcolor{gray!20}
        \multicolumn{8}{l}{\textit{Demonstration-force replay (\texttt{dataset})}} \\
        \textbf{Ours (Full)} & \textbf{86.94} & \textbf{89.82} & \textbf{17.02} & \textbf{28.91} & \textbf{0.219} & \textbf{2.81} & \textbf{93.22} \\
        Mismatched Forces & 78.21 & \underline{82.34} & 21.89 & \underline{30.70} & 0.230 & \underline{3.00} & 119.93 \\
        Random Force Only & 68.70 & 70.36 & 34.70 & 31.93 & 0.260 & 3.11 & 135.06 \\
        w/o External Forces & 62.82 & 64.67 & 35.75 & 34.07 & 0.674 & 4.88 & 145.85 \\
        w/o Feature Residual & \underline{81.15} & 79.94 & \underline{19.04} & 30.93 & \underline{0.221} & 3.17 & \underline{100.25} \\
        \hline
        \rowcolor{gray!20}
        \multicolumn{8}{l}{\textit{Random force (\texttt{random})}} \\
        \textbf{Ours (Full)} & \underline{75.15} & \underline{79.64} & \underline{23.96} & \underline{30.08} & \underline{0.211} & \underline{3.27} & \underline{117.85} \\
        Mismatched Forces & 72.39 & 76.05 & 24.78 & 32.94 & 0.222 & 3.28 & 169.69 \\
        Random Force Only & \textbf{75.27} & \textbf{79.94} & \textbf{23.88} & \textbf{30.01} & \textbf{0.196} & \textbf{3.20} & \textbf{114.16} \\
        w/o External Forces & 61.46 & 62.87 & 40.06 & 41.38 & 0.521 & 8.95 & 230.07 \\
        w/o Feature Residual & 71.76 & 73.35 & 26.67 & 30.99 & 0.255 & 3.55 & 163.34 \\
        \hline
        \rowcolor{gray!20}
        \multicolumn{8}{l}{\textit{No injected hand force (\texttt{none})}} \\
        \textbf{Ours (Full)} & \underline{92.73} & \underline{93.41} & \underline{12.29} & \underline{25.52} & \underline{0.161} & \underline{2.64} & \underline{61.90} \\
        Mismatched Forces & 86.18 & 86.23 & 21.58 & 27.96 & 0.209 & 2.89 & 78.84 \\
        Random Force Only & 85.34 & 85.63 & 22.72 & 29.47 & 0.182 & 3.00 & 91.67 \\
        w/o External Forces & \textbf{93.82} & \textbf{94.31} & \textbf{8.13} & \textbf{24.95} & \textbf{0.145} & \textbf{2.47} & \textbf{58.12} \\
        w/o Feature Residual& 83.29 & 81.44 & 24.79 & 28.27 & 0.216 & 3.01 & 99.16 \\
        \hline
    \end{tabular}%
    }
\end{table*}

\subsection{\rev{Dynamics-Feasible Data Retargeting and Augmentation}}

\subsubsection{\rev{Dynamics-Feasible Force Scaling}}


We first retarget the human whole-body motions to the 29-DoF Unitree G1 via General Motion Retargeting (GMR)~\cite{gmr} to obtain reference trajectories $(\mathbf{q}_t,\dot{\mathbf{q}}_t,\ddot{\mathbf{q}}_t)$, and determine the foot--ground contact state from foot geometry and kinematics.
To bridge the dynamic capability gap between human demonstrations and the robot's actuator and support limits, we apply a shared per-frame scaling factor $\alpha_t \in [0,1]$ to both hands while preserving the retargeted trajectory, motion timing, force directions, and relative bimanual load ratios. The whole-body dynamics at frame $t$ are given by
\begin{equation}
\mathbf{M}_t\ddot{\mathbf{q}}_t + \mathbf{h}_t = \mathbf{S}^\top\boldsymbol{\tau}_t + \mathbf{J}_{c,t}^\top\mathbf{f}_{c,t} + \alpha_t\mathbf{J}_{h,t}^\top\mathbf{F}_{h,t} ,
\label{eq:force_dynamics}
\end{equation}
\rev{where $\mathbf{M}_t$ and $\mathbf{h}_t$ denote the generalized mass matrix and nonlinear bias forces (including Coriolis, centrifugal, gravitational, and passive joint terms) at $(\mathbf{q}_t,\dot{\mathbf{q}}_t)$; $\mathbf{S}$ is the actuation selection matrix for joint torques $\boldsymbol{\tau}_t$; $\mathbf{f}_{c,t}$ and $\mathbf{J}_{c,t}$ are the stacked multi-point foot ground reaction forces and contact Jacobian; and $\mathbf{F}_{h,t}=[\mathbf{F}_{L,t}^\top,\mathbf{F}_{R,t}^\top]^\top$ with local-frame linear Jacobian $\mathbf{J}_{h,t}$ stacks the transformed bimanual reaction forces from~\eqref{eq:force_frame_transform}.}

\rev{Subject to joint torque margins $|\boldsymbol{\tau}_t| \le 0.8\,\boldsymbol{\tau}_{\max}$ and an inscribed octagonal friction-cone approximation $\mathbf{f}_{c,t} \in \mathcal{K}_8(\mu)$ (incorporating unilateral contact constraints with $\mu=0.6$), we solve two linear programs (LPs) at each frame to minimize and maximize $\alpha_t$ under~\eqref{eq:force_dynamics}, 
yielding the feasible scaling interval $\mathcal{I}_t = [\underline{\alpha}_t, \overline{\alpha}_t] \subseteq [0, 1]$, where $\underline{\alpha}_t$ prevents under-scaling loads needed to balance leaning postures within the support polygon.
To maximally preserve the demonstrated force magnitudes while suppressing frame-to-frame jumps, we then solve a rate-limited LP over each contiguous feasible segment:}
\begin{equation}
\max_{\{\widetilde{\alpha}_t\}} \sum_t \widetilde{\alpha}_t \quad \text{s.t.} \quad \widetilde{\alpha}_t \in \mathcal{I}_t, \;\; |\widetilde{\alpha}_{t+1}-\widetilde{\alpha}_t| \le \delta ,
\label{eq:force_scaling}
\end{equation}
\rev{where $\delta > 0$ bounds the per-step scaling rate, yielding dynamics-feasible hand forces $\widetilde{\mathbf{F}}_{h,t} = \widetilde{\alpha}_t \mathbf{F}_{h,t}$ for $h \in \{L,R\}$. Brief isolated infeasible frames ($\mathcal{I}_t = \emptyset$) caused by differentiation noise or contact transitions are bridged via linear interpolation of the scaled hand forces, whereas clips with sustained dynamically infeasible intervals are discarded.}

\subsubsection{\rev{Phase-Aligned Augmentation}}

\rev{To expand the training set while preserving phase--force correspondence, we retain the original demonstrations and jointly resample whole-body motions and hand interaction forces at speed factors of 0.9 and 1.1, followed by left--right mirroring of both body poses and bimanual forces. Joint velocities and accelerations are recomputed for all augmented trajectories, and only clips satisfying the robot's kinematic limits and the above dynamic feasibility checks are retained. Our final training corpus combines self-collected paired demonstrations---over 5,000 clips totaling more than 20~hours across pushing, pulling, lifting, pressing, opening, carrying, and supporting tasks---with over 13,000 open-source motion clips (exceeding 45~hours) aggregated from SEED~\cite{seed}, AMASS~\cite{mahmood2019amass}, OMOMO~\cite{li2023object}, and LaFAN1~\cite{lafan1}.}

\subsection{\rev{Force-Aware Policy Training with Feature-Space Residuals}}

\subsubsection{\rev{Base Policy Training}}

\rev{We train the teacher policy via PPO without external hand forces to establish baseline whole-body motion tracking (Fig.~\ref{fig:four_stage_framework}(b)). Operating at 50~Hz, the policy outputs scaled 29-DoF joint position offsets, which are added to the nominal standing pose as joint-level PD targets. Deployment observations comprise proprioceptive states, recent action history, relative root pose, reference height, target joint angles, and joint tracking errors. A privileged encoder maps base linear velocity, keypoint tracking errors, foot--ground contact forces, and bimanual 3D external forces (set to zero in this stage) into a latent representation, which is fed to the policy alongside the deployment observations. In parallel, we train the student's state estimator to predict this latent representation from the history of proprioceptive, reference, and action observations. The reward function combines root, keypoint, and joint tracking terms, auxiliary survival and reference foot-contact rewards, and regularization penalties on joint velocities, torques, and action rates.}

\subsubsection{\rev{External Force Adaptation}}
\rev{Building on the base policy, we introduce external hand loads by sampling self-collected demonstrations and open-source motions at a default ratio of $p=0.5$: paired demonstrations replay the dynamics-feasible bimanual forces $\widetilde{\mathbf{F}}_{h,t}$ frame by frame, whereas open-source motions apply 3D triangular-wave random forces with a per-hand peak of $\sim 50\,\mathrm{N}$ to improve disturbance robustness. 
Both force types are defined in each hand's local frame and rotated into the world frame when applied; since GMR aligns human and robot hand orientations, this preserves demonstrated load directions while ensuring global-heading invariance.
}
\rev{To balance load adaptation with unloaded tracking accuracy, we insert a bounded feature-space residual branch $R(\cdot)$ before the affine action head $\boldsymbol{\mu}(\mathbf{h})=\mathbf{W}\mathbf{h}+\mathbf{b}$:}
\begin{equation}
\mathbf{h}' = B(\mathbf{x}) + 0.05\,\tanh\!\bigl(R(\mathbf{x})\bigr) ,
\label{eq:feature_residual}
\end{equation}
\rev{where $\mathbf{x}$ concatenates the deployment observations and latent representation, and $B(\mathbf{x})\in\mathbb{R}^d$ denotes the base features.} 
During this stage, we jointly update $B(\cdot)$, $R(\cdot)$, the action head, and the privileged encoder. With $\Delta\mathbf{h}=0.05\,\tanh\bigl(R(\mathbf{x})\bigr)$, the residual branch adds a bounded action-mean modulation
\begin{equation}
\Delta\boldsymbol{\mu} = \mathbf{W}\Delta\mathbf{h} = \sum_{k=1}^{d}\Delta h_k\,\mathbf{w}_k ,
\label{eq:action_mean_change}
\end{equation}
where column $\mathbf{w}_k$ of $\mathbf{W}$ encodes a cross-joint coordination pattern. 
Jointly updating the warm-started $B(\cdot)$ accommodates large whole-body load compensation without the capacity limit of a frozen backbone, whereas the bounded $R(\cdot)$ absorbs sharp load-specific corrections without destabilizing the Stage-1 feature manifold, preserving unloaded tracking fidelity.

\subsubsection{\rev{State Estimation Optimization}}

\rev{We initialize the student policy with the Stage-2 teacher parameters and freeze its actor network, collecting rollouts with the student acting on its own predicted latent representations. Under this student-induced state distribution, we optimize the state estimator solely via mean-squared-error (MSE) loss to match the updated teacher privileged latents from the proprioceptive, reference, and action history.}

\subsubsection{\rev{Policy Fine-Tuning}}

\rev{Keeping the state estimator frozen throughout, we briefly warm up the value network and fine-tune the student actor end-to-end via PPO to adapt to the predicted latent representations under closed-loop execution. During fine-tuning, we introduce joint acceleration penalties alongside action-rate regularization to enhance motion smoothness and stability on hardware.}

\begin{table*}[t]
    \centering
    \caption{Comparison of Baseline Controllers' Tracking Performance under Load. Best results are in \textbf{bold}, and second-best are \underline{underlined}.}
    \label{tab:thor2_baseline_results}
    \footnotesize
    \setlength{\tabcolsep}{5.6pt}
    \renewcommand{\arraystretch}{1.4} 
    \resizebox{\textwidth}{!}{%
    \begin{tabular}{lcccccccc}
        \hline
        Method
        & FATS (0--100)$\uparrow$
        & SR (\%)$\uparrow$
        & TSR (\%)$\uparrow$
        & $E_{\mathrm U}$ (mm)$\downarrow$
        & $E_{\mathrm L}$ (mm)$\downarrow$
        & $E_{\mathrm R}$ (m)$\downarrow$
        & $E_{\mathrm{rot}}$ ($^{\circ}$)$\downarrow$
        & $E_{\mathrm{H}}^{95}$ (mm)$\downarrow$ \\[2pt]
        \hline
        SONIC & 62.65 & 81.44 & 71.86 & 25.38 & 44.79 & 0.542 & 5.77 & 121.51\\
        TWIST2 & 56.80 & 76.05 & 68.86 & 27.23 & 41.64 & 0.713 & 15.56 & 138.62\\
        GMT & 51.38 & 73.35 & 63.77 & 30.14 & 42.13 & 0.581 & 28.47 & 159.48\\
        HEFT & \underline{72.28} & \underline{86.83} & \underline{78.14} & \underline{24.12} & \underline{32.52} & \underline{0.518} & \underline{5.38} & \underline{109.57}\\
        \textbf{Thor2 (Ours)} & \textbf{83.26} & \textbf{92.81} & \textbf{85.33} & \textbf{20.18} & \textbf{32.45} & \textbf{0.325} & \textbf{3.69} & \textbf{104.67}\\
        \hline
    \end{tabular}%
    }
\end{table*}

\section{Experiments}
\label{sec:thor2_experiments}
\providecommand{\ThorPending}{\textemdash}


\rev{We evaluate Thor2 in simulation and on hardware across three progressive levels: controlled ablations and dual-source data-mixture analysis to validate our core designs, multi-load simulation benchmarks and zero-shot real-world deployment against state-of-the-art whole-body controllers, and closed-loop autonomous forceful manipulation with high-level VLA policies.} 
All whole-body control policies are trained in mjlab~\cite{mjlab} using a simulated 29-DoF Unitree G1 humanoid, requiring 12~hours on a single server with eight NVIDIA A100 GPUs (40~GB each), and all experiments use strictly disjoint training and test sets.


\rev{To evaluate policy performance, we adopt the WBI-Arena benchmark~\cite{WBI-Arena} with refined evaluation metrics: we use the Force-Aware Tracking Score (FATS, 0--100; higher is better) to aggregate tracking performance under external loads},
and report survival rate (SR, rollouts completing without falls or protective stops) and tracking success rate (TSR, additionally requiring any sustained threshold violation to remain under 0.20~s) to characterize policy completion. Here, the TSR thresholds are 75~mm for upper- and lower-body keypoints, 300~mm for horizontal root position, 150~mm for left and right hand positions, and 30$^{\circ}$ for root and hand orientations. Tracking accuracy is characterized by the instantaneous root-frame upper- and lower-body keypoint errors $E_{\mathrm{U}}$ and $E_{\mathrm{L}}$, together with the globally aligned horizontal root-position and orientation errors $E_{\mathrm{R}}$ and $E_{\mathrm{rot}}$. Moreover, since hand tracking accuracy is critical for contact-rich manipulation~\cite{gentlehumanoid,falcon,heft}, we use the root-frame 95th-percentile 3D bimanual hand position error $E_{\mathrm{H}}^{95}$ to capture hand drift, preventing time-averaging from masking severe transient deviations.

\begin{figure}[t]
    \centering
    \includegraphics[width=1.0\linewidth]{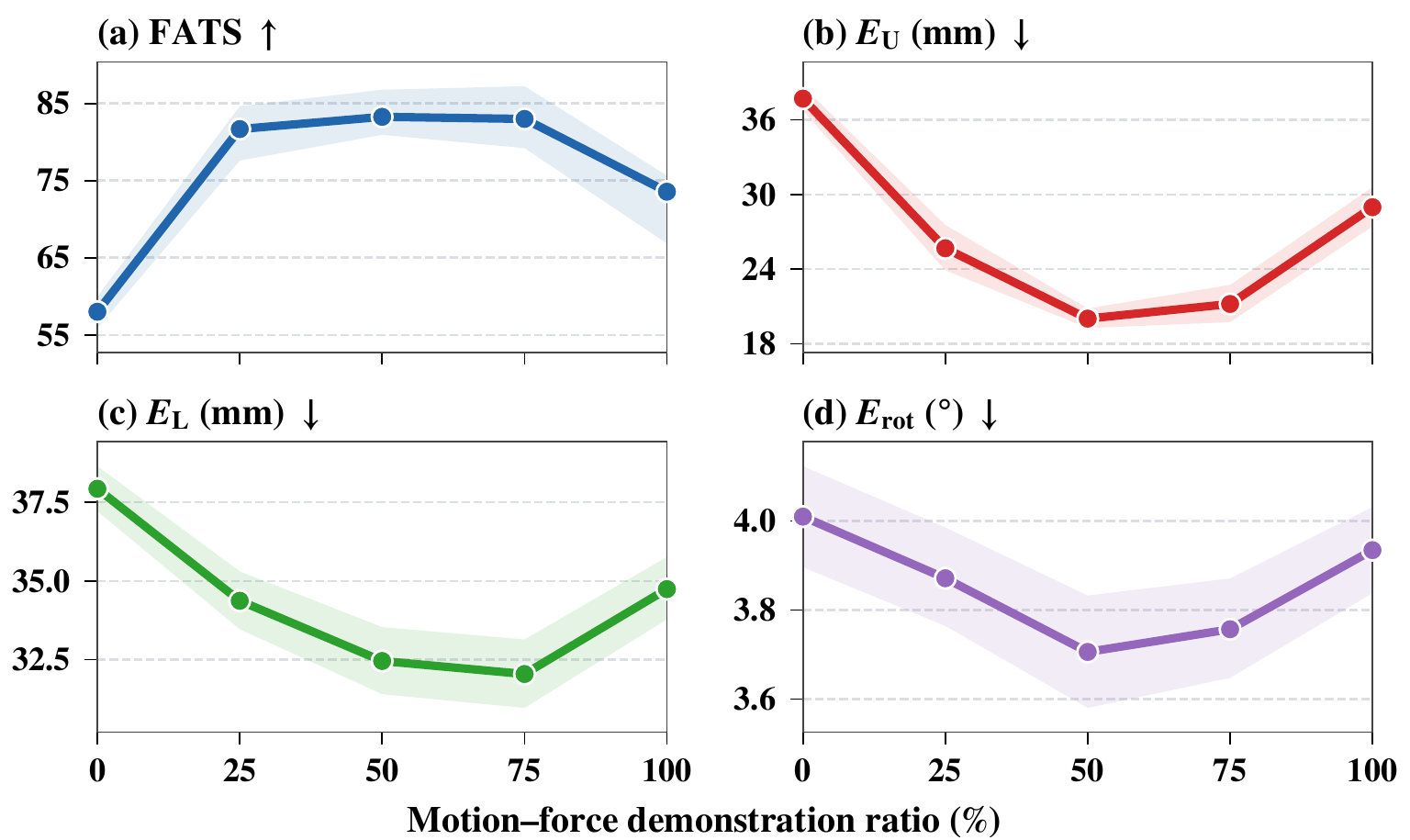}
    \caption{Effect of the motion--force demonstration ratio ($100p\%$) during training on (a) FATS, (b) $E_{\mathrm{U}}$, (c) $E_{\mathrm{L}}$, and (d) $E_{\mathrm{rot}}$. All policies are evaluated on a fixed mixed test set comprising 50\% demonstration clips with recorded hand forces and 50\% open-source motion clips with random hand forces; shaded bands denote pointwise 95\% confidence intervals from 5{,}000 paired bootstrap resamples.}
    \label{fig:thor2_demo_ratio}
\end{figure}

\subsection{\rev{Ablation Studies under Varying Hand Loads}}
\label{subsec:thor2_exp_pairing}

\rev{To isolate the contributions of phase-aligned motion--force correspondence, external force source, and feature-space residual adaptation, we compare five training variants on the held-out demonstration test set: \textbf{Ours (Full)} samples paired demonstration clips (with their retargeted hand forces) and open-source clips (with random hand perturbations) equally (50\% each); \textbf{Mismatched Forces} retains the same sampling and random perturbations but pairs each demonstration clip with hand forces recorded from a different clip; \textbf{Random Force Only} applies random hand perturbations to all training clips; \textbf{w/o External Forces} trains without external hand loads as an unloaded upper bound; and \textbf{w/o Feature Residual} removes the feature-space residual branch from Ours (Full) under identical training data and loads. Each test clip is evaluated under three hand-loading regimes: demonstration-force replay (\texttt{dataset}) for target-load tracking, random hand forces (\texttt{random}) for disturbance robustness, and no injected hand force (\texttt{none}) to assess unloaded tracking fidelity.}

\rev{As shown in Table~\ref{tab:thor2_sim_results}, under the \texttt{dataset} condition, Ours (Full) ranks first across all metrics, achieving a FATS of 86.94, a TSR of 89.82\%, and a 95th-percentile hand drift $E_{\mathrm{H}}^{95}$ of 93.22~mm. Although Mismatched Forces observes the exact same recorded force distribution during training, disrupting the original pairing drops FATS by 8.73~points and TSR by 7.48~percentage points, while degrading $E_{\mathrm{H}}^{95}$ to 119.93~mm. Moreover, Ours (Full) outperforms Mismatched Forces on every metric under both \texttt{random} and \texttt{none}. This shows that exposure to realistic force distributions alone is insufficient; preserving the correspondence between each motion phase and its associated hand loads is essential for learning coordinated whole-body compensation.}

\rev{Comparing Ours (Full) with Random Force Only, the two perform nearly identically under \texttt{random}. However, Random Force Only degrades markedly under the other two regimes, dropping to a FATS of 68.70 and an $E_{\mathrm{H}}^{95}$ of 135.06~mm under \texttt{dataset}, and to a FATS of 85.34 with $E_{\mathrm{U}}$ rising to 22.72~mm under \texttt{none}. By contrast, Ours (Full) ranks second across every metric under \texttt{none}, trailing the w/o External Forces upper bound by only 1.09~points in FATS and 0.90~percentage points in TSR while keeping $E_{\mathrm{H}}^{95}$ at 61.90~mm. These results indicate that dual-source paired training substantially mitigates the trade-off between load adaptation and tracking fidelity, balancing target-load tracking and disturbance robustness while largely preserving unloaded tracking capability.}

\rev{In the residual ablation, Ours (Full) outperforms w/o Feature Residual on every metric across all three loading regimes. Most notably, under \texttt{none}, removing the residual branch causes the sharpest performance drop among all force-adapted variants: relative to Ours (Full), FATS drops by 9.44~points, TSR falls by 11.97~percentage points, $E_{\mathrm{U}}$ more than doubles, and $E_{\mathrm{H}}^{95}$ degrades to 99.16~mm.}
This confirms the benefit of decoupling load modulation through a bounded feature-space residual branch: compared with forcing a single backbone to absorb external loads directly, residual adaptation mitigates representational interference and accommodates hand loads while effectively preserving the learned motion-tracking prior.

\subsection{\rev{Dual-Source Data Mixture Analysis}}
\label{subsec:thor2_exp_proportion}

\rev{To examine how the mixing ratio between paired demonstrations and open-source motions affects performance, we train five policies with different probabilities $p \in \{0,\,0.25,\,0.5,\,0.75,\,1\}$ of sampling a paired demonstration clip (and $1-p$ for an open-source clip under random hand perturbations), keeping the architecture, optimization settings, and training budget fixed. All five policies are evaluated on a fixed mixed test set comprising 50\% demonstration clips with recorded hand forces and 50\% open-source clips with random hand forces (Fig.~\ref{fig:thor2_demo_ratio}).
Across all four metrics, performance exhibits a clear non-monotonic trend: as $p$ increases from 0 to 0.5, FATS rises sharply while all tracking errors drop substantially; overall performance peaks in the $p \in [0.5, 0.75]$ regime, with $E_{\mathrm{U}}$ and $E_{\mathrm{rot}}$ minimized at $p=0.5$ and $E_{\mathrm{L}}$ minimized at $p=0.75$; further increasing $p$ to 1 (relying solely on self-collected demonstrations) lowers FATS and worsens all three tracking errors.}

\begin{figure}[!t]
    \centering
    \includegraphics[width=\linewidth]{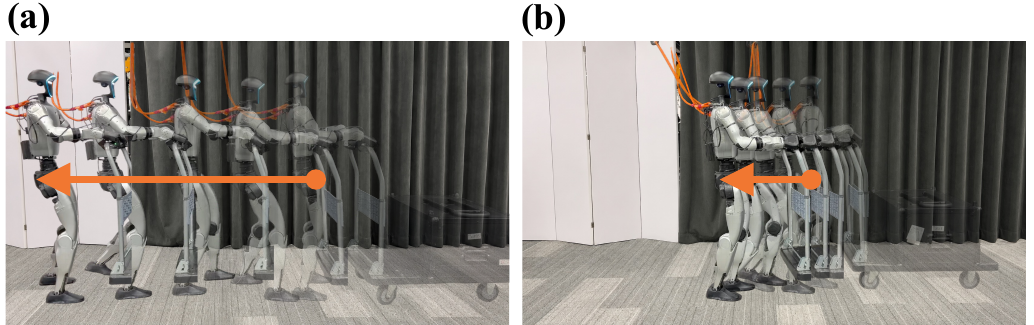}
    \caption{\rev{Real-world controlled backward cart-pulling comparison on the Unitree G1 under a 40~kg payload, shown as time-lapse composites: (a)~Thor2 (Ours) and (b)~SONIC.}}
    \label{fig:real_cart_pull_compare}
\end{figure}

\begin{figure*}[!t]
    \centering
    \includegraphics[width=\textwidth]{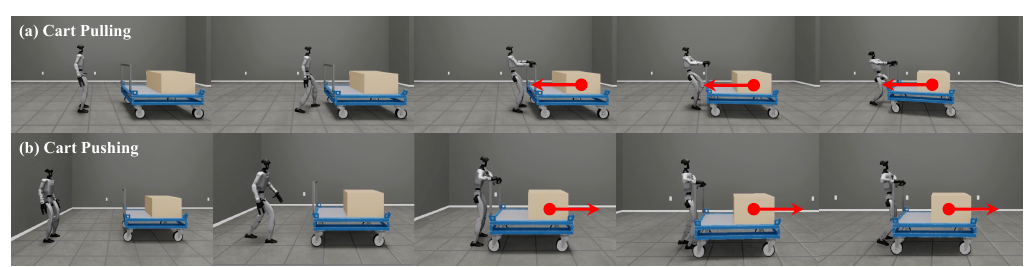}
    \caption{Autonomous cart pushing and pulling in Isaac Lab. Given visual
observations and a language instruction, the high-level GR00T
vision--language--action (VLA) policy generates motion commands for the
Unitree G1 humanoid. A low-level whole-body controller executes these
commands to push or pull the cart toward the specified goal.}
\label{fig:thor2_vla_cart}
\end{figure*}

\rev{This non-monotonic trend reveals a clear complementarity between the two data sources. At $p=0$, the policy experiences only phase-decoupled random perturbations and cannot learn realistic force--posture coupling, hitting a distinct performance ceiling; conversely, at $p=1$, constrained by the limited coverage of motion--force combinations in the self-collected dataset, the policy over-specializes to demonstrated contact patterns at the expense of generalization on underrepresented motions. Consequently, synchronized motion--force demonstrations need not span the entire motion space: mixing a modest 20-hour paired demonstration set with 45~hours of random-force open-source motions at $p \in [0.5, 0.75]$ balances task-specific contact precision with scalable whole-body robustness, supporting our choice of $p=0.5$ in the preceding ablation.}

\subsection{Comparison with Baseline Controllers}
\label{subsec:thor2_exp_baselines}

To evaluate the whole-body motion-tracking capability of different controllers in scenarios involving force interaction, we compare \rev{Thor2} (Full) with SONIC~\cite{sonic}, TWIST2~\cite{twist2}, GMT~\cite{gmt}, and HEFT~\cite{heft} on the fixed mixed test set used in Fig.~\ref{fig:thor2_demo_ratio}. 
We evaluate all baselines in mjlab using their officially released Unitree G1 checkpoints and official deployment configurations, with identical test clips, per-clip loads, scoring rules, and protection and tracking thresholds for all controllers.

As shown in Table~\ref{tab:thor2_baseline_results}, \rev{Thor2} ranks first across all metrics, achieving a FATS of \rev{83.26}, an SR of 92.81\%, and a TSR of \rev{85.33\%}, exceeding the second-best baseline HEFT by \rev{10.98~points in FATS, 5.98~percentage points in SR, and 7.19~percentage points in TSR}. \rev{In terms of tracking accuracy, Thor2 likewise outperforms all baselines across every error metric, reducing global horizontal root-position error $E_{\mathrm{R}}$ by 37.3\% relative to HEFT while keeping the root-frame 95th-percentile hand drift $E_{\mathrm{H}}^{95}$ at 104.67~mm.} Taken together with the comparison between \rev{Ours (Full) and Mismatched Forces} in Table~\ref{tab:thor2_sim_results}, these results further confirm that preserving the phase-aligned correspondence between reference motions and hand loads effectively \rev{suppresses global root drift and hand deviation under load}.

To further validate load-bearing control during real-world physical interaction, we deploy Thor2 zero-shot onto a physical Unitree G1 humanoid without hand force sensors via real-time VR teleoperation, accomplishing five contact-rich tasks: pulling a loaded cart, lifting a water bag, opening a refrigerator door, opening a microwave door, and opening a heavy conference-room door (Fig.~\ref{fig:real_world_tasks}). 
Furthermore, for a controlled comparison under a 40~kg cart payload without operator compensation, we replay an identical pre-recorded backward-pulling reference trajectory from the same initial handle grasp over 15 trials per controller (counting trials completed without falls, stalls, or protective stops). SONIC succeeds in only 2/15 trials (13.3\%), stalling against the pulling resistance (Fig.~5(b)), while Random Force Only reaches 9/15 (60.0\%). In contrast, Thor2 (Full) achieves 14/15 (93.3\%) success; trained on aligned motion--force priors, the policy effectively coordinates the whole body to exert force and pull the heavy cart smoothly (Fig.~5(a)).

\subsection{Closed-Loop Autonomous Manipulation with VLA}
\label{subsec:thor2_exp_sim_cart}


To evaluate whether Thor2’s improved whole-body tracking under load translates into stronger high-level autonomous manipulation during sustained forceful contact, we adapt two goal-driven closed-loop tasks from WBI-Arena ~\cite{WBI-Arena}—cart pulling and cart pushing (Fig.~\ref{fig:thor2_vla_cart})—distinguishing contact establishment from subsequent object manipulation while adopting our own cart-mass randomization and VR-teleoperated policy fine-tuning settings.
In both tasks, the robot must autonomously approach the cart, raise its arms to grasp the handle with its dexterous hands, and subsequently pull or push the cart over a specified distance. External loads arise from physical contact or grasp constraints between the robot and the cart and vary dynamically with their relative motion.

An operator uses a VR system in simulation to collect 100 teleoperated demonstrations per task with \rev{Thor2} (Full) and SONIC serving separately as the low-level controller, and each dataset is used independently to fine-tune the corresponding NVIDIA Isaac GR00T~\cite{isaacgroot} and $\pi_{0.5}$~\cite{black2025pi_0} high-level VLA policies for fair in-distribution comparison.
During evaluation, each fine-tuned high-level policy is paired with its matched low-level controller to form four configurations, each tested over 180~trials; in every trial, the initial cart position is uniformly sampled within a $40\,\mathrm{cm} \times 70\,\mathrm{cm}$ rectangle, and the cart mass varies randomly within 60--150~kg.

We evaluate performance using four metrics: Task success, the percentage of trials in which the cart is pulled or pushed at least 1~m in the target direction within a 40~s time limit without falls, protective stops, or contact loss; Stage~1: Handle grasp, determined by simultaneous bimanual handle contact; Stage~2: Cart pulling / pushing, the task success rate among trials reaching Stage~1; and Completion time, averaged over successful trials.

As shown in Table~\ref{tab:thor2_sim_cart_results}, across both high-level VLA policies and both pulling and pushing tasks, \rev{Thor2} (Full) substantially improves task success rates and shortens completion times. A stage-wise breakdown shows that \rev{Thor2} (Full) and SONIC achieve comparable Stage~1 handle-grasp rates, with both controllers reliably following high-level commands during unloaded approach and grasping. However, upon entering Stage~2 cart pulling and pushing against cart-weight resistance, SONIC---lacking paired motion--force training---suffers a sharp drop in success rate, whereas \rev{Thor2} (Full) maintains high success rates via whole-body force adaptation, confirming that its advantage lies primarily in sustained loaded interaction.

\begin{table}[!t]
    \centering
    \caption{Comparison of Thor2 (Full) and SONIC on autonomous cart pulling and pushing under the GR00T and $\pi_{0.5}$ high-level policies (180 trials per configuration). Best results within each high-level policy are in \textbf{bold}.}
    \label{tab:thor2_sim_cart_results}
    \small
    \setlength{\tabcolsep}{3.8pt}
    \renewcommand{\arraystretch}{1.2}

    \resizebox{\columnwidth}{!}{%
    \begin{tabular}{lcccc}
        \toprule
        \multicolumn{1}{c}{\multirow{2}{*}{\raisebox{-0.2ex}{Metric}}}
        & \multicolumn{2}{c}{GR00T}
        & \multicolumn{2}{c}{$\boldsymbol{\pi_{0.5}}$} \\
        \cmidrule(lr){2-3}
        \cmidrule(lr){4-5}
        & Thor2 (Full) & SONIC & Thor2 (Full) & SONIC \\
        \midrule

        \rowcolor{gray!15}
        \multicolumn{5}{l}{Cart Pulling} \\

        Task success (\%)$\uparrow$
        & \textbf{81.11} & 54.44
        & \textbf{62.78} & 42.22 \\

        Stage~1: Handle grasp (\%)$\uparrow$
        & 87.78 & \textbf{89.44}
        & \textbf{70.56} & 68.33 \\

        Stage~2: Cart pulling (\%)$\uparrow$
        & \textbf{92.41} & 60.87
        & \textbf{88.98} & 61.79 \\

        Completion time (s)$\downarrow$
        & \textbf{11.27} & 13.87
        & \textbf{15.18} & 21.24 \\
        \midrule

        \rowcolor{gray!15}
        \multicolumn{5}{l}{Cart Pushing} \\

        Task success (\%)$\uparrow$
        & \textbf{73.33} & 23.33
        & \textbf{47.22} & 12.78 \\

        Stage~1: Handle grasp (\%)$\uparrow$
        & 86.11 & \textbf{90.00}
        & \textbf{66.67} & 60.56 \\

        Stage~2: Cart pushing (\%)$\uparrow$
        & \textbf{85.16} & 25.93
        & \textbf{70.83} & 21.10 \\

        Completion time (s)$\downarrow$
        & \textbf{13.98} & 15.20
        & \textbf{18.20} & 20.96 \\

        \bottomrule
    \end{tabular}%
    }
\end{table}




\section{Conclusion}

We presented Thor2, a force-aware humanoid whole-body control framework learned from synchronized human motion--force demonstrations. By integrating spatiotemporally aligned human interaction priors into dual-source residual learning and implicit state estimation, Thor2 balances external-load robustness with unloaded tracking fidelity without requiring hand force sensors at deployment. Multi-load simulation comparisons, zero-shot sim-to-real transfer, and closed-loop VLA manipulation experiments on the Unitree G1 confirm that phase-aligned motion--force priors provide a reliable low-level execution foundation for contact-rich whole-body control and high-level autonomous manipulation. As our current work centers on bimanual end-effector interactions on a single platform, future work will explore whole-body multi-contact interactions involving the forearms and torso, transfer across additional humanoid platforms, and broader real-world autonomous dexterous manipulation.

\bibliographystyle{IEEEtran}
\bibliography{IEEEabrv,mybibfile}

@inproceedings{twist2,
  title={TWIST2: Scalable, Portable, and Holistic Humanoid Data Collection System},
  author={Ze, Yanjie and Zhao, Siheng and Wang, Weizhuo and Kanazawa, Angjoo and Duan, Rocky and Abbeel, Pieter and Shi, Guanya and Wu, Jiajun and Liu, C. Karen},
  booktitle={2026 IEEE International Conference on Robotics and Automation (ICRA)},
  year={2026},
  organization={IEEE}
}

@inproceedings{gmr,
  title={Retargeting Matters: General Motion Retargeting for Humanoid Motion Tracking},
  author={Araujo, Joao Pedro and Ze, Yanjie and Xu, Pei and Wu, Jiajun and Liu, C. Karen},
  booktitle={2026 IEEE International Conference on Robotics and Automation (ICRA)},
  year={2026},
  organization={IEEE}
}

@misc{mjlab,
      title={mjlab: A Lightweight Framework for GPU-Accelerated Robot Learning}, 
      author={Kevin Zakka and Qiayuan Liao and Brent Yi and Louis Le Lay and Koushil Sreenath and Pieter Abbeel},
      year={2026},
      eprint={2601.22074},
      archivePrefix={arXiv},
      primaryClass={cs.RO},
      url={https://arxiv.org/abs/2601.22074}, 
}

@inproceedings{humanplus,
  title={HumanPlus: Humanoid Shadowing and Imitation from Humans},
  author={Fu, Zipeng and Zhao, Qingqing and Wu, Qi and Wetzstein, Gordon and Finn, Chelsea},
  booktitle={Proceedings of The 8th Conference on Robot Learning},
  pages={2828--2844},
  year={2025},
  volume={270},
  series={Proceedings of Machine Learning Research},
  publisher={PMLR}
}

@article{brace,
  title={BRACE: Adapting Whole-Body References for Force and Terrain Aware Humanoid Motion Tracking},
  author={Harithas, Sudarshan and Yu, Chen and Borbon, Juan and Mondal, Shubhankar and Zha, Winston and Sridhar, Srinath and Zhang, Dingqi and Wang, Jiuguang},
  journal={arXiv preprint arXiv:2610.07052},
  year={2026}
}

@misc{beyondmimic,
      title={BeyondMimic: From Motion Tracking to Versatile Humanoid Control via Guided Diffusion}, 
      author={Qiayuan Liao and Takara E. Truong and Xiaoyu Huang and Yuman Gao and Guy Tevet and Koushil Sreenath and C. Karen Liu},
      year={2025},
      eprint={2508.08241},
      archivePrefix={arXiv},
      primaryClass={cs.RO},
      url={https://arxiv.org/abs/2508.08241}, 
}

@inproceedings{asap,
  title={ASAP: Aligning Simulation and Real-World Physics for Learning Agile Humanoid Whole-Body Skills},
  author={He, Tairan and Gao, Jiawei and Xiao, Wenli and Zhang, Yuanhang and Wang, Zi and Wang, Jiashun and Luo, Zhengyi and He, Guanqi and Sobanbab, Nikhil and Pan, Chaoyi and Yi, Zeji and Qu, Guannan and Kitani, Kris and Hodgins, Jessica and Fan, Linxi Jim and Zhu, Yuke and Liu, Changliu and Shi, Guanya},
  booktitle={Proceedings of Robotics: Science and Systems},
  year={2025},
  doi={10.15607/RSS.2025.XXI.066}
}

@article{gentlehumanoid,
  title={Gentlehumanoid: Learning upper-body compliance for contact-rich human and object interaction},
  author={Lu, Qingzhou and Feng, Yao and Shi, Baiyu and Piseno, Michael and Bao, Zhenan and Liu, C Karen},
  journal={IEEE Robotics and Automation Letters},
  year={2026},
  publisher={IEEE}
}

@misc{thor,
      title={Thor: Towards Human-Level Whole-Body Reactions for Intense Contact-Rich Environments}, 
      author={Gangyang Li and Qing Shi and Youhao Hu and Jincheng Hu and Zhongyuan Wang and Xinlong Wang and Shaqi Luo},
      year={2025},
      eprint={2510.26280},
      archivePrefix={arXiv},
      primaryClass={cs.RO},
      url={https://arxiv.org/abs/2510.26280}, 
}

@inproceedings{h2o,
  title={Learning human-to-humanoid real-time whole-body teleoperation},
  author={He, Tairan and Luo, Zhengyi and Xiao, Wenli and Zhang, Chong and Kitani, Kris and Liu, Changliu and Shi, Guanya},
  booktitle={2024 IEEE/RSJ International Conference on Intelligent Robots and Systems (IROS)},
  pages={8944--8951},
  year={2024},
  organization={IEEE}
}

@misc{omnih2o,
      title={OmniH2O: Universal and Dexterous Human-to-Humanoid Whole-Body Teleoperation and Learning}, 
      author={Tairan He and Zhengyi Luo and Xialin He and Wenli Xiao and Chong Zhang and Weinan Zhang and Kris Kitani and Changliu Liu and Guanya Shi},
      year={2024},
      eprint={2406.08858},
      archivePrefix={arXiv},
      primaryClass={cs.RO},
      url={https://arxiv.org/abs/2406.08858}, 
}

@misc{gmt,
      title={GMT: General Motion Tracking for Humanoid Whole-Body Control}, 
      author={Zixuan Chen and Mazeyu Ji and Xuxin Cheng and Xuanbin Peng and Xue Bin Peng and Xiaolong Wang},
      year={2025},
      eprint={2506.14770},
      archivePrefix={arXiv},
      primaryClass={cs.RO},
      url={https://arxiv.org/abs/2506.14770}, 
}

@article{sonic,
  title={Sonic: Supersizing motion tracking for natural humanoid whole-body control},
  author={Luo, Zhengyi and Yuan, Ye and Wang, Tingwu and Li, Chenran and Casta{\~n}eda, Fernando and Chen, Sirui and Cao, Zi-Ang and Li, Jiefeng and Minor, David and Ben, Qingwei and others},
  journal={Science Robotics},
  volume={11},
  number={117},
  pages={eaed4592},
  year={2026},
  publisher={American Association for the Advancement of Science}
}

@misc{falcon,
      title={FALCON: Learning Force-Adaptive Humanoid Loco-Manipulation}, 
      author={Yuanhang Zhang and Yifu Yuan and Prajwal Gurunath and Ishita Gupta and Shayegan Omidshafiei and Ali-akbar Agha-mohammadi and Marcell Vazquez-Chanlatte and Liam Pedersen and Tairan He and Guanya Shi},
      year={2025},
      eprint={2505.06776},
      archivePrefix={arXiv},
      primaryClass={cs.RO},
      url={https://arxiv.org/abs/2505.06776}, 
}

@article{isaacgroot,
  author  = {Bjorck, Johan and Casta{\~n}eda, Fernando and Cherniadev, Nikita and Da, Xingye and Ding, Runyu and Fan, Linxi and others},
  title   = {{GR00T} {N1}: An Open Foundation Model for Generalist Humanoid Robots},
  journal = {arXiv preprint arXiv:2503.14734},
  year    = {2025}
}

@misc{WBI-Arena,
      title={WBI-Arena: Benchmarking Humanoid Whole-Body Intelligence in Physical Interaction}, 
      author={Chenhao Yu and Hongwu Wang and Weitao Zhang and Youhao Hu and Jiachen Zhang and Gangyang Li and Alois Knoll and Shaqi Luo},
      year={2026},
      eprint={2607.06052},
      archivePrefix={arXiv},
      primaryClass={cs.RO},
      url={https://arxiv.org/abs/2607.06052}, 
}

@article{heft,
  author  = {Liu, Chenxin and Lu, Qingzhou and Yang, Guangxiao and
             Shi, Xuanyang and Yang, Chenghan and Guo, Yanjiang and
             Chen, Jianyu},
  title   = {{HEFT}: Heavy-Payload Full-size Humanoid Teleoperation with
             Privileged Motion Guidance and Windowed Payload Curriculum},
  journal = {arXiv preprint arXiv:2607.02332},
  year    = {2026}
}

@article{peng2018deepmimic,
  title={Deepmimic: Example-guided deep reinforcement learning of physics-based character skills},
  author={Peng, Xue Bin and Abbeel, Pieter and Levine, Sergey and Van de Panne, Michiel},
  journal={ACM Transactions On Graphics (TOG)},
  volume={37},
  number={4},
  pages={1--14},
  year={2018},
  publisher={ACM, New York, NY, USA}
}

@article{peng2021amp,
  title={Amp: Adversarial motion priors for stylized physics-based character control},
  author={Peng, Xue Bin and Ma, Ze and Abbeel, Pieter and Levine, Sergey and Kanazawa, Angjoo},
  journal={ACM Transactions on Graphics (ToG)},
  volume={40},
  number={4},
  pages={1--20},
  year={2021},
  publisher={ACM, New York, NY, USA}
}

@inproceedings{ji2026exbody2,
  title={Exbody2: Advanced expressive humanoid whole-body control},
  author={Ji, Mazeyu and Peng, Xuanbin and Liu, Fangchen and Li, Jialong and Yang, Ge and Cheng, Xuxin and Wang, Xiaolong},
  booktitle={2026 IEEE International Conference on Robotics and Automation (ICRA)},
  pages={613--620},
  year={2026},
  organization={IEEE}
}

@inproceedings{tirinzoni2025zero,
  title={Zero-shot whole-body humanoid control via behavioral foundation models},
  author={Tirinzoni, Andrea and Touati, Ahmed and Farebrother, Jesse and Guzek, Mateusz and Kanervisto, Anssi and Xu, Yingchen and Lazaric, Alessandro and Pirotta, Matteo},
  booktitle={International Conference on Learning Representations},
  volume={2025},
  pages={21693--21748},
  year={2025}
}

@inproceedings{mahmood2019amass,
  title={AMASS: Archive of motion capture as surface shapes},
  author={Mahmood, Naureen and Ghorbani, Nima and Troje, Nikolaus F and Pons-Moll, Gerard and Black, Michael J},
  booktitle={Proceedings of the IEEE/CVF international conference on computer vision},
  pages={5442--5451},
  year={2019}
}

@inproceedings{bhatnagar2022behave,
  title={Behave: Dataset and method for tracking human object interactions},
  author={Bhatnagar, Bharat Lal and Xie, Xianghui and Petrov, Ilya A and Sminchisescu, Cristian and Theobalt, Christian and Pons-Moll, Gerard},
  booktitle={2022 IEEE/CVF Conference on Computer Vision and Pattern Recognition (CVPR)},
  pages={15914--15925},
  year={2022},
  organization={IEEE}
}

@article{li2023object,
  title={Object motion guided human motion synthesis},
  author={Li, Jiaman and Wu, Jiajun and Liu, C Karen},
  journal={ACM Transactions on Graphics (TOG)},
  volume={42},
  number={6},
  pages={1--11},
  year={2023},
  publisher={ACM, New York, NY, USA}
}

@inproceedings{liu2025forcemimic,
  title={Forcemimic: Force-centric imitation learning with force-motion capture system for contact-rich manipulation},
  author={Liu, Wenhai and Wang, Junbo and Wang, Yiming and Wang, Weiming and Lu, Cewu},
  booktitle={2025 IEEE International Conference on Robotics and Automation (ICRA)},
  pages={1105--1112},
  year={2025},
  organization={IEEE}
}

@article{liu2025factr,
  title={Factr: Force-attending curriculum training for contact-rich policy learning},
  author={Liu, Jason Jingzhou and Li, Yulong and Shaw, Kenneth and Tao, Tony and Salakhutdinov, Ruslan and Pathak, Deepak},
  journal={arXiv preprint arXiv:2502.17432},
  year={2025}
}

@article{werling2023addbiomechanics,
  title={AddBiomechanics: Automating model scaling, inverse kinematics, and inverse dynamics from human motion data through sequential optimization},
  author={Werling, Keenon and Bianco, Nicholas A and Raitor, Michael and Stingel, Jon and Hicks, Jennifer L and Collins, Steven H and Delp, Scott L and Liu, C Karen},
  journal={Plos one},
  volume={18},
  number={11},
  pages={e0295152},
  year={2023},
  publisher={Public Library of Science, San Francisco, CA USA}
}

@inproceedings{han2023groundlink,
  title={Groundlink: A dataset unifying human body movement and ground reaction dynamics},
  author={Han, Xingjian and Senderling, Ben and To, Stanley and Kumar, Deepak and Whiting, Emily and Saito, Jun},
  booktitle={SIGGRAPH Asia 2023 Conference Papers},
  pages={1--10},
  year={2023}
}

@misc{seed,
  author       = {{Bones Studio}},
  title        = {{BONES-SEED}: Skeletal Everyday Embodiment Dataset},
  year         = {2025},
  howpublished = {[Online]. Available: https://huggingface.co/datasets/bones-studio/seed}
}

@article{lafan1,
  author  = {Harvey, F{\'e}lix G. and Yurick, Mike and Nowrouzezahrai, Derek and Pal, Christopher},
  title   = {Robust Motion In-Betweening},
  journal = {ACM Transactions on Graphics},
  volume  = {39},
  number  = {4},
  pages   = {60:1--60:12},
  year    = {2020}
}

@article{black2025pi_0,
  title = {{$\pi_{0.5}$}: a Vision-Language-Action Model with Open-World Generalization},
  author = {{Physical Intelligence} and Black, Kevin and Brown, Noah
            and Darpinian, James and Dhabalia, Karan and Driess, Danny
            and Esmail, Adnan and Equi, Michael and Finn, Chelsea
            and Fusai, Niccolo and others},
  journal = {arXiv preprint arXiv:2504.16054},
  year = {2025}
}

\end{document}